\documentclass[letterpaper]{article} 
\usepackage[submission]{aaai2027}  
\usepackage[hyphens]{url}  
\usepackage{graphicx} 
\usepackage{natbib}  
\usepackage{caption} 
\usepackage{algorithm}
\usepackage{algorithmic}
\usepackage{multirow}
\usepackage[table]{xcolor}

\usepackage{colortbl}
\usepackage{pifont}
\usepackage{amsmath}
\usepackage{amsfonts}

\usepackage{newfloat}
\usepackage{listings}
\DeclareCaptionStyle{ruled}{labelfont=normalfont,labelsep=colon,strut=off} 
\floatstyle{ruled}
\newfloat{listing}{tb}{lst}{}
\floatname{listing}{Listing}
\nocopyright

\usepackage{booktabs}

\title{FAHA-SR: A Frequency-Aware Hybrid Attention Framework For Efficient Image Super-Resolution}
\affiliations{

}

\author{
    Ying Liang\textsuperscript{\rm 1},
    Yunhao Zeng\textsuperscript{\rm 1},
    Xinning Chai\textsuperscript{\rm 1},
    Haibin Wang\textsuperscript{\rm 2},
    Li Song\textsuperscript{\rm 1},
    Zhengxue Cheng\textsuperscript{\rm 1}\corresponding
}
\affiliations{
    \textsuperscript{\rm 1}School of Integrated Circuits, Shanghai Jiao Tong University, Shanghai, China\\
    \textsuperscript{\rm 2}Shenzhen Transsion Holdings Co., Ltd., Shenzhen, China\\
    \{forest726, sjtu.zzyh, chaixinning, song\_li, zxcheng\}@sjtu.edu.cn,
    haibin.wang@transsion.com
}

\begin{document}

\maketitle

\begin{abstract}
Hybrid attention mechanisms have emerged as a promising paradigm in computer vision, offering superior long-range and local modeling capabilities with reduced complexity. In this work, we propose FAHA-SR, a lightweight Frequency-Aware Hybrid Attention framework for image super-resolution. FAHA-SR strategically integrates Swin Transformer Blocks (STBs) for fine-grained local feature extraction and Linear Attention Blocks (LABs) for efficient global context modeling, achieving a favorable trade-off between performance and efficiency. Specifically, the LAB is composed of Frequency-Aware Spatial Mixing, Frequency-Aware Channel Mixing, and a gating mechanism to enhance feature interaction and high-frequency detail reconstruction. Frequency-Aware Omnishift (FAO-Shift) and Content-Adaptive Bi-directional Weighted Key-Value (CA-BiWKV) are designed to enrich multi-directional spatial interactions and alleviate the inherent causal modeling limitations of linear attention. The network is trained end-to-end using a hybrid loss combining pixel-wise reconstruction and wavelet-domain perceptual objectives. Extensive experiments demonstrate that FAHA-SR achieves superior parameter efficiency across multiple super-resolution benchmarks, reducing the number of parameters by 24.81\% while still outperforming MambaIRv2-light by an average of 0.07~dB PSNR on five test sets for 4$\times$ lightweight super-resolution. Code will be available in the near future.
\end{abstract}


\section{Introduction}
Efficient image super-resolution aims to reconstruct high-resolution images from low-resolution observations with reduced computational complexity, representing a fundamental problem in low-level computer vision. The rise of deep learning has significantly advanced the reconstruction performance, catalyzing a paradigm shift from traditional model-based optimization methods to data-driven approaches. 

Early deep learning–based efficient image super-resolution methods predominantly rely on Convolutional Neural Networks (CNNs), such as SRCNN \cite{SRCNN} and VDSR \cite{VDSR}. While effective at local feature extraction, these models struggle to capture long-range spatial dependencies due to the inherently limited receptive fields of convolution operations. The emergence of Vision Transformers (ViTs) \cite{ViT} introduce a new modeling paradigm by enabling global context modeling through the self-attention mechanism. Transformer-based approaches, including SwinIR \cite{SwinIR} and ELAN \cite{ELAN}, achieve superior performance across diverse super-resolution benchmarks. However, the quadratic computational complexity of self-attention with respect to image resolution poses a significant efficiency bottleneck, limiting their scalability for practical deployment.
\begin{figure}[t]
    \centering
    \includegraphics[width=\linewidth]{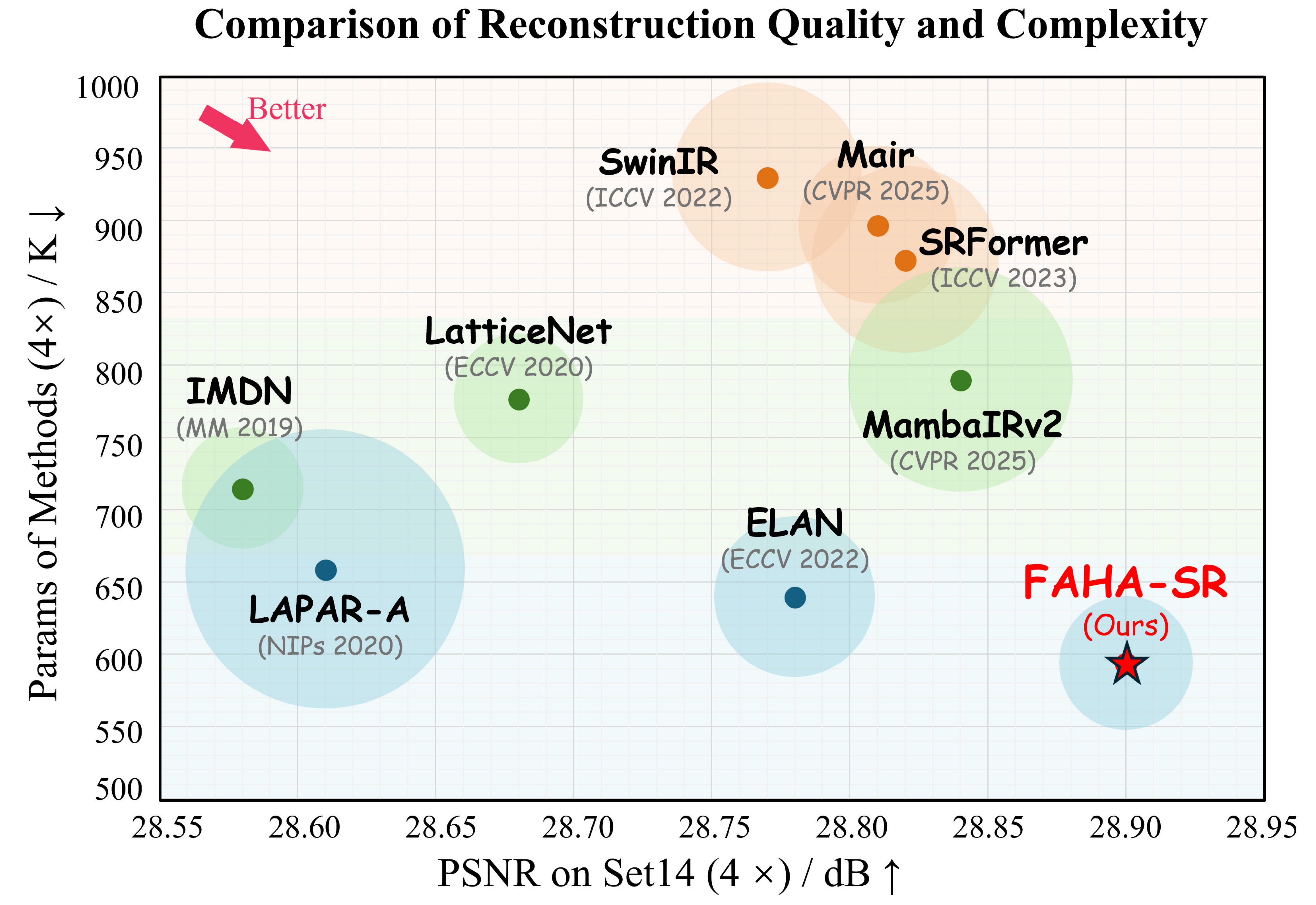}
    \captionsetup{skip=2.5pt}
    \caption{Quality-efficiency comparison of $4\times$ lightweight SR methods on Set14. PSNR, parameters, and MACs are represented by the x-axis, y-axis, and circle size, respectively.}
    \label{fig:teaser}
    \vspace{-1.5em}
\end{figure}

Linear attention has recently attracted growing interest as an alternative to traditional self-attention. Representative approaches include RWKV \cite{RWKV}, Mamba \cite{Mamba}, and DeltaNet \cite{DeltaNet}. By reformulating the attention operation through recursive state updates or kernel-based approximations, these models achieve linear computational complexity with respect to sequence length. Building upon these advances, models like MambaIRv2 \cite{MambaIRv2}, MaIR \cite{MaIR}, and ACL \cite{ACL} demonstrates promising potential for efficient image super-resolution. However, traditional linear attention attends only to preceding tokens, limiting its ability to capture complex 2D interactions. In addition, the relatively restricted receptive field further hinders the extraction of fine-grained local details. Although auxiliary strategies such as bi-directional scanning can partially mitigate these limitations, they still struggle to achieve competitive performance and require deeper network to improve quality, which in turn introduces substantial computational overhead.

To address these challenges, we propose a lightweight Frequency-Aware Hybrid Attention Image Super-Resolution framework (FAHA-SR). By integrating window-based self-attention for fine-grained local feature reconstruction with linear attention for global dependency modeling, FAHA-SR achieves an effective trade-off between restoration quality and computational efficiency with a shallow network.

Building upon this hybrid attention architecture, we further introduce a Content-Adaptive Bi-directional Weighted Key-Value (CA-BiWKV) operator and a wavelet-based Frequency-Aware OmniShift (FAO-Shift) module to alleviate the limitations of causal modeling and enlarge the receptive field of the LAB. The proposed framework is trained end-to-end using a hybrid loss function that combines a pixel-wise reconstruction objective with a wavelet-domain perceptual component, thereby promoting the recovery of high-frequency details. Extensive experiments demonstrate that FAHA-SR achieves superior reconstruction quality with substantially reduced complexity. Specifically, for the $4\times$ lightweight super-resolution task, FAHA-SR requires 24.81\% fewer parameters and 36.64\% fewer MACs than MambaIRv2 \cite{MambaIRv2}, while achieving better performance on nearly all benchmarks. Qualitative comparisons on Set14 \cite{Set14} for $4\times$ lightweight super-resolution are presented in Fig.~\ref{fig:teaser}. The main contributions can be summarized as follows:
\begin{itemize}
    \item We propose a hybrid-attention lightweight image super-resolution framework that jointly leverages self-attention for fine-grained local feature modeling and linear attention for efficient global context aggregation, delivering a superior balance between effectiveness and efficiency. 
    \item We introduce a novel linear attention block, which integrates a Frequency-Aware Spatial Mixing module, a Frequency-Aware Channel Mixing module, and a gating module, to improve high-frequency details reconstruction. In addition, CA-BiWKV and FAO-Shift are further developed to better capture 2D spatial dependencies.
    \item Extensive experiments on multiple SR benchmarks demonstrate that FAHA-SR achieves superior reconstruction performance with significantly reduced complexity. Specifically, FAHA-SR requires 24.81\% fewer parameters than MambaIRv2 while achieving an average PSNR gain of 0.07~dB for the $4\times$ lightweight SR task.
\end{itemize}

\section{Related Work}
\subsection{Efficient Image Super-Resolution}
Efficient image super-resolution aims to reconstruct visually faithful high-resolution images from their low-resolution counterparts under stringent computational constraints. Currently, Convolutional Neural Networks (CNNs) and Transformers represent the two dominant paradigms in this field. Early CNN-based approaches \cite{IMDN, RFDN} excel at capturing local spatial patterns through hierarchical feature extraction but are fundamentally constrained by the limited receptive fields of convolution operations. Transformer-based models, in contrast, are effective at modeling long-range dependencies but suffer from quadratic computational complexity with respect to image resolution. SwinIR \cite{SwinIR} adopts a shifted window self-attention mechanism to reduce the quadratic complexity of conventional global self-attention. Restormer \cite{Restormer} reformulates self-attention along the channel dimension to achieve linear complexity with respect to spatial resolution. More recently, hybrid attention mechanisms have emerged as a promising architectural paradigm \cite{HAT, RAG, MambaIR, MambaIRv2, MaIR}. 

Beyond improving architectural efficiency, another line of research focuses on enhancing the reconstruction of high-frequency details. Since low-frequency components dominate the energy distribution of natural images, traditional super-resolution methods operating directly in the spatial domain tend to exhibit an inherent low-frequency bias. To alleviate this limitation, frequency-domain techniques have been increasingly incorporated into efficient super-resolution pipelines to enhance high-frequency detail recovery \cite{FSR, FabNet, DFAN}. Despite these significant advances, existing methods still struggle to achieve a satisfactory trade-off between computational efficiency and representational capacity, motivating the need for more principled and effective network designs.

\subsection{Linear Attention Mechanism}
Linear-complexity alternatives to the traditional self-attention mechanism can be broadly categorized into three main paradigms: state-space models (SSMs), gated linear recurrent neural networks (RNNs), and linear attention mechanisms. State-space models, such as S4 \cite{S4} and Mamba \cite{Mamba}, provide a principled and efficient framework for sequential data modeling by mapping input sequences into latent state representations. Gated linear recurrent neural networks, e.g., HGRN \cite{HGRN} and Griffin \cite{Griffin}, enhance recurrent architectures with data-dependent gating mechanisms to improve gradient propagation. Linear attention mechanisms, in contrast, reformulate standard self-attention to reduce computational complexity from $\mathcal{O}(N^2)$ to $\mathcal{O}(N)$ with respect to sequence length. Representative approaches, including GLA \cite{GLA}, RetNet \cite{RetNet}, DeltaNet \cite{DeltaNet}, and RWKV (Receptive Weighted Key-Value) \cite{RWKV}, have demonstrated strong performance across diverse sequence modeling tasks. In this work, we adopt RWKV \cite{RWKV} as the linear attention backbone of our hybrid framework, leveraging its efficient global context modeling to further enhance restoration efficiency.

\section{Methodology}
\subsection{Overall Architecture}
\begin{figure*}[t]
    \centering
    \includegraphics[width=\linewidth]{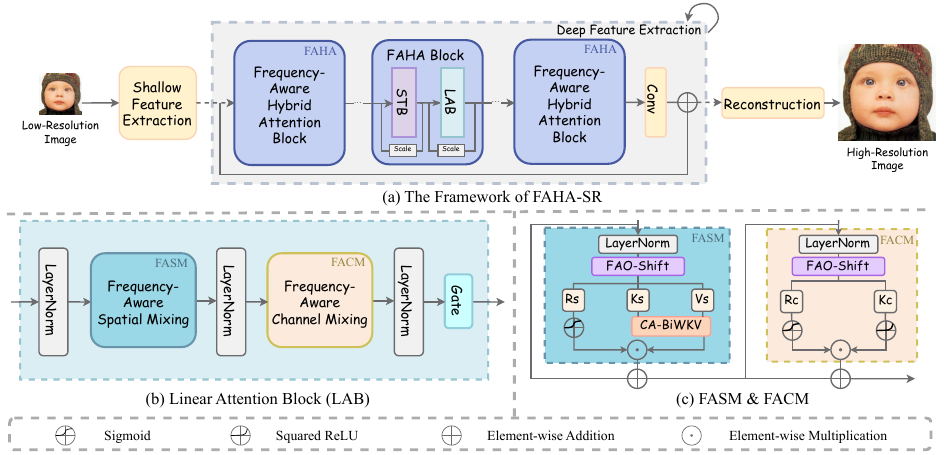}
    \caption{Overview of the proposed FAHA-SR framework. (a) Architecture of FAHA-SR. The framework comprises three key stages: shallow feature extraction, deep feature extraction, and high-resolution reconstruction. Each FAHA block integrates a Swin Transformer Block (STB) and a Linear Attention Block (LAB). (b) Structure of the LAB. Each LAB consists of a FASM, a FACM, and a gating module. (c) Detailed design of FASM and FACM modules. The FAO-Shift incorporates spatial and frequency branches to expand the receptive field of the LAB. CA-BiWKV is employed for content-adaptive feature aggregation.}
    \label{fig:overview}
\end{figure*}

\textbf{Network Structure: }Following established image SR architectures \cite{SwinIR, MaIR, MambaIRv2}, our FAHA-SR network adopts a three-stage pipeline comprising shallow feature extraction, deep feature extraction, and high-quality reconstruction, as illustrated in Fig.~\ref{fig:overview}(a). In the shallow feature extraction stage, the low-resolution input is mapped to shallow features via a 3$\times$3 convolution.

The deep feature extraction stage is composed of Frequency-Aware Hybrid Attention Blocks (FAHA blocks), each comprising a window-based Swin Transformer Block (STB) and a Linear Attention Block (LAB). By leveraging the proposed hybrid attention design, FAHA-SR achieves comparable performance to MambaIRv2 \cite{MambaIRv2} with a much shallower network architecturey.

Each STB is composed of a shifted window-based multi-head self-attention and a Gated MLP for local feature modeling. Each LAB consists of three key components, namely Frequency-Aware Spatial Mixing (FASM), Frequency-Aware Channel Mixing (FACM), and gating module, as shown in Fig.~\ref{fig:overview}(b). The output features of the STB are processed along both spatial and channel dimensions within LAB, facilitating inter-dimensional information exchange. A gating module further introduced to enhance the overall expressiveness. In the high-quality reconstruction stage, we apply pixel shuffle upsampling followed by a $3\times3$ convolution to progressively reconstruct the high-resolution image.

\noindent\textbf{Loss Function: }Since natural images exhibit a dominant low-frequency energy distribution, optimizing solely with $\mathcal{L}_1$ tends to bias the reconstruction toward low-frequency components. To alleviate this limitation, we introduce a wavelet-based frequency-aware loss, denoted as $\mathcal{L}_{swt}$ \cite{SWTloss}, which explicitly encourages the model to recover high-frequency information. Specifically, the stationary wavelet transform (SWT) decomposes an input image $x_{\mathrm{in}}$ into four frequency subbands, as defined in Eq.~\ref{eq:swt}.
\begin{equation}
\mathrm{SWT}(x_{\mathrm{in}}) = 
\begin{cases}
LL = x_{\mathrm{in}} \ast (f_L \otimes f_L), \\
LH = x_{\mathrm{in}} \ast (f_L \otimes f_H), \\
HL = x_{\mathrm{in}} \ast (f_H \otimes f_L), \\
HH = x_{\mathrm{in}} \ast (f_H \otimes f_H),
\end{cases}
\label{eq:swt}
\end{equation}
where $f_L$ and $f_H$ denote the low- and high-pass wavelet filters, $\ast$ denotes convolution, $\otimes$ denotes tensor multiplication. Considering human visual system is more sensitive to luminance information, we calculate $\mathcal{L}_{swt}$ on the luminance channel. The final $\mathcal{L}_{swt}$ loss is formulated in Eq.~\ref{eq:swt loss}.
\begin{equation}
\mathcal{L}_{\mathrm{swt}} = 
\mathbb{E}_{C \in \{LL, LH, HL, HH\}}
\left[
\lambda_C \cdot ||C_y-C_{\hat{y}}\big||_1
\right],
\label{eq:swt loss}
\end{equation}
where $C_y$ and $C_{\hat{y}}$ denote the SWT subbands of the ground-truth and reconstructed images in the luminance channel, $\lambda_C$ controls the relative contribution of each frequency subband. The overall hybrid loss $\mathcal{L}_{sr}$ is formally defined in Eq.~\ref{eq:hybloss}.
\begin{equation}
    \mathcal{L}_{sr} = \mathcal{L}_1 + \mathcal{L}_{swt}
    \label{eq:hybloss}
\end{equation}

\begin{figure*}[t]
    \centering
    \includegraphics[width=\linewidth]{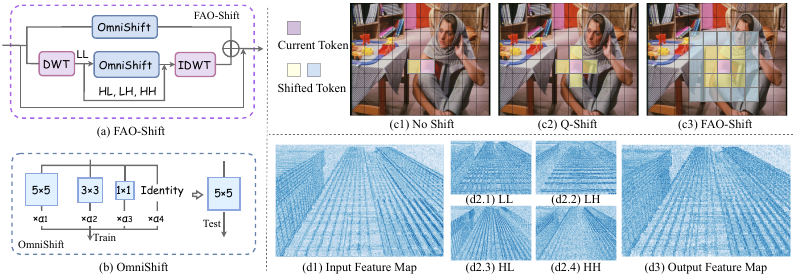}
    \caption{Overview and feature visualization of FAO-Shift. (a) Overall architecture of FAO-Shift, consisting of spatial and frequency branches. (b) Structure of OmniShift with re-parameterization for efficient inference. (c) Comparison of different shift mechanisms in the spatial domain. (d) Activation maps of the input feature, wavelet subbands, and output feature. The $LL$ subband mainly contains low-frequency information, while the $LH$, $HL$, and $HH$ subbands capture horizontal, vertical, and diagonal high-frequency components. The output feature shows enhanced responses to high-frequency structures.}
    \label{fig:Shift}
\end{figure*}
\subsection{Frequency-Aware OmniShift (FAO-Shift)}
\label{subsec:FAO-Shift}
Existing linear attention models face two critical challenges when applied to visual tasks: (1) limited local context modeling capability and (2) insufficient high-frequency detail preservation due to their emphasis on efficient long-range dependency modeling. Inspired by the feature shifting strategy in \cite{FS-RWKV}, we propose a Frequency-Aware OmniShift (FAO-Shift) module to address these limitations. As illustrated in Fig.~\ref{fig:Shift}(a), FAO-Shift jointly processes input features in the spatial and frequency domains, enabling more effective fine-grained detail reconstruction.

In the spatial branch, we employ the OmniShift operator \cite{RestoreRWKV}, as illustrated in Fig.~\ref{fig:Shift}(b). As shown in Fig.~\ref{fig:Shift}(c2), the Q-Shift operation in Vision-RWKV \cite{VisionRWKV} primarily performs feature shifting along horizontal and vertical directions, which limits its capability to model diverse spatial interactions in two-dimensional images. To capture more comprehensive multi-directional spatial dependencies, we introduce OmniShift with multiple convolutional branches using different kernel sizes. Furthermore, a re-parameterization strategy is applied to merge these branches during inference, reducing computational overhead while preserving the representation capability.

In the frequency branch, we employ the discrete wavelet transform (DWT) for frequency decomposition, leveraging its computational efficiency and inherent multi-scale hierarchical structure. The input feature is decomposed into four subbands, ${LL, LH, HL, HH}$, via DWT. To effectively preserve high-frequency information, OmniShift is applied exclusively to the low-frequency subband $LL$, while the high-frequency subbands ${LH, HL, HH}$ remain unchanged. The processed low-frequency component is then recombined with the unmodified high-frequency components via the inverse discrete wavelet transform (IDWT), yielding more discriminative frequency-enhanced feature representations for subsequent restoration. As shown in Fig.~\ref{fig:Shift}(d), after processing by FAO-Shift, the feature map exhibits increased sensitivity to high-frequency details such as fine contours and edges.

\subsection{Frequency-Aware Spatial Mixing (FASM)}
\label{subsec:FASM}
As illustrated in Fig.~\ref{fig:overview}(c), the input feature $\mathbf{f}_{in}$ of FASM is first processed by the FAO-Shift and then projected into three branches to generate the spatial receptance $\mathbf{R}_s$, spatial key $\mathbf{K}_s$, and spatial value $\mathbf{V}_s$. The sigmoid-activated receptance $\mathbf{R}_s$ serves as an element-wise adaptive gating mechanism, while $\mathbf{K}_s$ and $\mathbf{V}_s$ are fed into the Content-Adaptive Bi-directional Weighted Key-Value (CA-BiWKV) operator to perform content-aware spatial feature aggregation.

Though the FAO-Shift enhances local spatial interactions in LAB, the shift operation alone remains insufficient to model long-range dependencies among non-local spatial tokens due to the causal sequential formulation of RWKV \cite{RWKV}. To alleviate this limitation, Vision-RWKV \cite{VisionRWKV} introduces the BiWKV mechanism, which adopts a bidirectional scanning strategy and controls token interactions through a learnable time-decay factor $w$. However, using fixed time-decay parameters for different inputs limits the adaptability to diverse image contents, potentially degrading reconstruction performance. To address this issue, we propose the Content-Adaptive BiWKV (CA-BiWKV) mechanism, which extends BiWKV with a content-dependent modulation factor to dynamically adjust the time-decay behavior according to input characteristics. The detailed formulation of CA-BiWKV is presented in Eq.~\ref{eq:ca_biwkv}.
\begin{equation}
\text{wkv}_t = \frac{\sum_{i=0, i \neq t}^{T-1}e^{-(|t-i|-1)/T \cdot w(f)+k_i}v_i+e^{u+k_t}v_t}{\sum_{i=0,i\neq t}^{T-1}e^{-(|t-i|-1)/T\cdot w(f)+k_i}+e^{u+k_t}},
\label{eq:ca_biwkv}
\end{equation}
where $T=H \times W$ denotes the total number of image tokens, $k_i$ and $v_i$ denote the key and value of the $i$-th token. Different from the fixed decay parameters setting in BiWKV, the proposed content-adaptive decay function $w(f)$ dynamically adjusts the token interaction weights according to the input content, as formulated in Eq.~\ref{eq:time decay}.
\begin{equation}
w(f) = [\sigma\left(\mathrm{GeLU}(f\mathbf{W}_2)\mathbf{W}_1\right)+1]w,
\label{eq:time decay}
\end{equation}
where $\sigma(\cdot)$ denotes the sigmoid activation function, $w$ represents a learnable parameter. The output of FASM is obtained via element-wise modulation, as shown in Eq.~\ref{eq:fasm output}.
\begin{equation}
    o_s = [\sigma(\mathbf{R}_s)\odot wkv]\mathbf{W}_O
    \label{eq:fasm output}
\end{equation}
where $\odot$ represents element-wise multiplication, $wkv$ is the output of CA-BiWKV, and $\mathbf{W}_O$ is a projection matrix.

\subsection{Frequency-Aware Channel Mixing (FACM)}
\label{subsec:FACM}
The spatially mixed feature $o_s$ is subsequently fed into the FACM module for channel dependency modeling. Specifically, after Layer Normalization and FAO-Shift processing, two parallel linear projections are applied to generate the channel-wise receptance $\mathbf{R}_c$ and key $\mathbf{K}_c$ representations.

In the FACM, $\mathbf{V}_c$ is generated by applying a Squared ReLU activation to $K_c$, followed by a linear projection (Eq.~\ref{eq:channel V}).
\begin{equation}
    \mathbf{V}_c = \text{ReLU}^2(\mathbf{K}_c) \mathbf{W}_V
    \label{eq:channel V}
\end{equation}

The channel-mixed output is obtained by modulating $\mathbf{V}_c$ with receptance gate, followed by a linear projection (Eq.~\ref{eq:facm output}).
\begin{equation}
    o_c = [\sigma(\mathbf{R}_c) \odot \mathbf{V}_c]\mathbf{W}_O,
    \label{eq:facm output}
\end{equation}

FACM enables the network to capture channel-wise correlations, complementing the spatial dependency modeling of FASM. An additional gating mechanism is introduced at the end of LAB to enhance nonlinear feature transformation. The final output of the LAB is computed as shown in Eq.~\ref{eq:lab output}.
\begin{equation}
f_o = \text{Gate}(o_c)
\label{eq:lab output}
\end{equation}

By leveraging the complementary strengths of STB and LAB, FAHA-SR achieves comparable reconstruction performance to MambaIRv2 \cite{MambaIRv2} while reducing the parameter count by an average of 25.07\% across 2$\times$, 3$\times$ and 4$\times$ lightweight image super-resolution benchmarks.

\section{Experiments}
\textbf{Experimental Setting: }Following previous works \cite{SwinIR, MambaIRv2}, we employ standard data augmentation strategies, including horizontal flipping and random rotations by $90^\circ$, $180^\circ$, and $270^\circ$. The initial learning rate is set to $2\times10^{-4}$ for all scaling factors ($2\times$, $3\times$, and $4\times$). All models are optimized using Adam \cite{Adam} with $\beta_1=0.9$ and $\beta_2=0.999$ under a step-wise learning rate decay schedule, and trained for 500,000 iterations on two RTX 3090 with the same training configuration. Following \cite{SwinIR, MambaIRv2}, FAHA-SR is trained on the DIV2K dataset \cite{DIV2K} and evaluated on five standard benchmarks: Set5 \cite{Set5}, Set14 \cite{Set14}, B100 \cite{BSDS100}, Urban100 \cite{Urban100}, and Manga109 \cite{Manga109}. Computational efficiency is evaluated using Params and MACs, both measured for reconstructing low-resolution inputs to a resolution of $1280\times720$.

\noindent\textbf{Quantitative Results: }As reported in Tab.~\ref{tab:lightweight_SR}, FAHA-SR achieves superior performance on nearly all benchmarks, consistently outperforming MambaIRv2-light \cite{MambaIRv2} with average PSNR gains of 0.01~dB, 0.06~dB, and 0.07~dB across five test sets for $2\times$, $3\times$, and $4\times$ super-resolution. FAHA-SR achieves particularly strong improvements on Manga109 \cite{Manga109}, surpassing MambaIRv2-light by 0.10~dB, 0.12~dB, and 0.12~dB in PSNR under the three scaling settings. Moreover, FAHA-SR requires 25.32\%, 25.10\%, and 24.81\% fewer parameters than MambaIRv2-light for $2\times$, $3\times$, and $4\times$ SR, while reducing MACs by 38.81\%, 37.65\%, and 36.64\%. These results demonstrate that FAHA-SR achieves a favorable balance between reconstruction quality and computational efficiency.

\begin{figure*}[t]
    \centering
    \includegraphics[width=\linewidth]{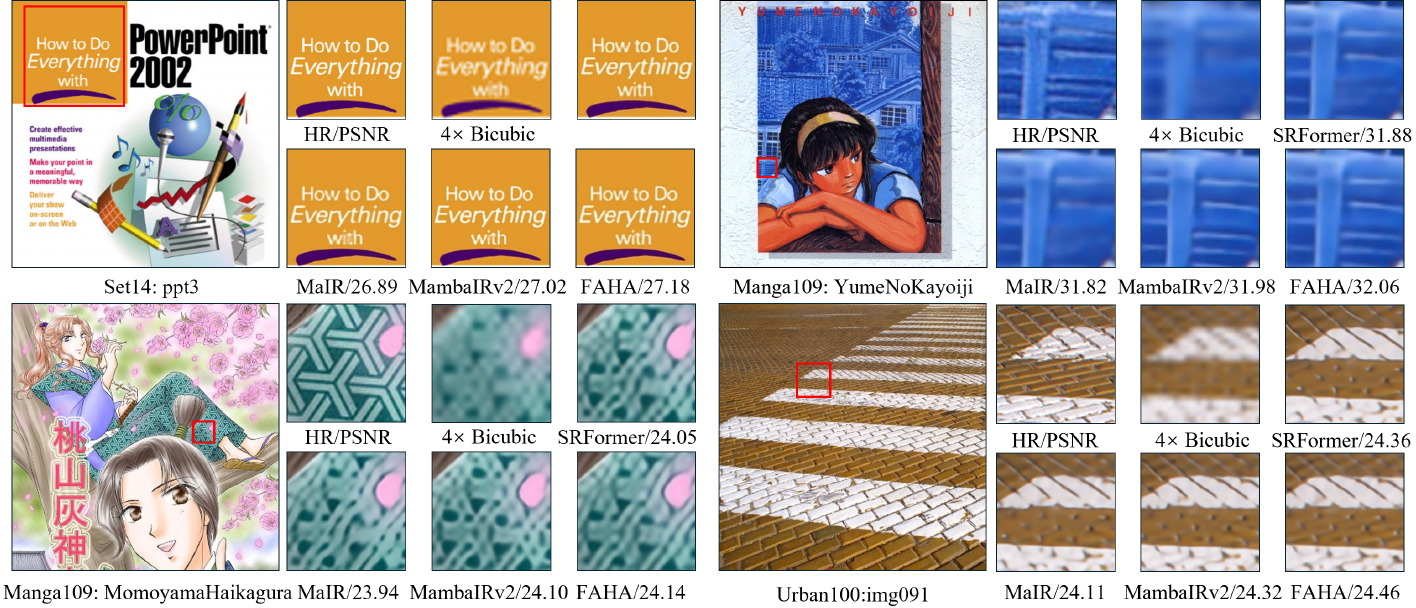}
    \caption{Qualitative comparison of 4$\times$ lightweight image super-resolution. We compare FAHA-SR with representative lightweight variants of SRFormer, MaIR, and MambaIRv2. The annotated values indicate the corresponding PSNR$\uparrow$ (~dB).}
    \label{fig:qualitative}
\end{figure*}

\noindent\textbf{Qualitative Results: }Qualitative comparisons presented in Fig.~\ref{fig:qualitative} further support the quantitative results of FAHA-SR. Compared with other competitive lightweight super-resolution methods, including SRFormer-light \cite{SRFormer}, MaIR-tiny \cite{MaIR}, and MambaIRv2-light \cite{MambaIRv2}, FAHA-SR consistently achieves more faithful recovery of fine-grained structures across diverse image contents, particularly improving the reconstruction of text regions and high-frequency textures. These results demonstrate that the proposed hybrid attention design effectively combines local detail extraction and global context modeling, leading to more structure-aware feature representations and enhanced reconstruction quality.

\noindent\textbf{Complexity Comparison: }We further evaluate the practical deployment efficiency of lightweight super-resolution models on the $2\times$ task at output resolutions of 256$\times$256, 1280$\times$720, and 1920$\times$1080, as shown in Tab.~\ref{tab:complexity}. Runtime is averaged over three independent runs, each with 100 warmup iterations and 150 test iterations using a batch size of 1 on a single NVIDIA RTX 3090 GPU. As reported in Tab.~\ref{tab:complexity}, the proposed FAHA-SR requires 38.81\% fewer MACs than MambaIRv2-light \cite{MambaIRv2} at 1280$\times$720 and reduces inference time by 34.36\%, while maintaining comparable reconstruction quality across five benchmarks.
\begin{table}[t]
    \centering 
    \setlength{\tabcolsep}{2pt}
    \begin{tabular}{lccccc}
        \toprule
        \textbf{Method} & \textbf{Res.}& \textbf{Params} & \textbf{MACs} & \textbf{Time} \\
        \midrule
        SRFormer-light & 256$\times$256 & 853 & 16.4 & \underline{66.16}\\
        MaIR-tiny & 256$\times$256 & 878 & \underline{14.8} & 142.35\\
        MambaIRv2-light & 256$\times$256 & \underline{774} & 19.9 & 73.40\\
        \textbf{FAHA-SR (Ours)} & \textbf{256$\times$256} & \textbf{578} & \textbf{13.7} & \textbf{58.91}\\
        \midrule
        SRFormer-light & 1280$\times$720 & 853 & 236.3 & 1198.83\\
        MaIR-tiny & 1280$\times$720 & 878 & \underline{174.1} & 2110.59 \\
        MambaIRv2-light & 1280$\times$720 & \underline{774} & 286.3 & \underline{1170.83}\\
        \textbf{FAHA-SR (Ours)} & \textbf{1280$\times$720} & \textbf{578} & \textbf{175.2} & \textbf{768.53}\\
        \midrule
        SRFormer-light & 1920$\times$1080 & 853 & 523.8 & \underline{3229.94}\\
        MaIR-tiny & 1920$\times$1080 & 878 & \underline{467.6} & 5124.42\\
        MambaIRv2-light & 1920$\times$1080 & \underline{774} & 634.8 & 3975.50\\
        \textbf{FAHA-SR (Ours)} & \textbf{1920$\times$1080} & \textbf{578} & \textbf{384.6} & \textbf{1984.87}\\
        \bottomrule
    \end{tabular}
    \caption{Comparison of computational complexity for 2$\times$ lightweight super-resolution. Params, MACs and Time are reported in thousands (K), gigas (G) and milliseconds (ms).}
    \label{tab:complexity}
\end{table}
\begin{table*}[t]
    \centering
    \setlength{\tabcolsep}{0.2pt}
    \begin{tabular}{@{}lcccccccccccc@{}}
        \toprule
        & & & \multicolumn{2}{c}{\textbf{Set5}} & \multicolumn{2}{c}{\textbf{Set14}} & \multicolumn{2}{c}{\textbf{B100}} & \multicolumn{2}{c}{\textbf{Urban100}} & \multicolumn{2}{c}{\textbf{Manga109}} \\
        \multirow{-2}{*}{\textbf{Method}} & \multirow{-2}{*}{\textbf{Params}} & \multirow{-2}{*}{\textbf{MACs}} & PSNR$\uparrow$ & SSIM$\uparrow$ & PSNR$\uparrow$ & SSIM$\uparrow$ & PSNR$\uparrow$ & SSIM$\uparrow$ & PSNR$\uparrow$ & SSIM$\uparrow$ & PSNR$\uparrow$ & SSIM$\uparrow$ \\
        \hline
        \multicolumn{13}{c}{\textbf{2$\times$}} \\
        \hline
        CARN \cite{CARN} & 1,592 & 222.8 & 37.76 & 0.9590 & 33.52 & 0.9166 & 32.09 & 0.8978 & 31.92 & 0.9256 & 38.36 & 0.9765 \\
        IMDN \cite{IMDN} & 694 & 155.8 & 38.00 & 0.9605 & 33.63 & 0.9177 & 32.19 & 0.8996 & 32.17 & 0.9283 & 38.88 & 0.9774 \\
        LAPAR-A \cite{LAPAR-A} & 548 & 171.0 & 38.01 & 0.9605 & 33.62 & 0.9183 & 32.19 & 0.8999 & 32.10 & 0.9283 & 38.67 & 0.9772 \\
        LatticeNet \cite{LatticeNet} & 756 & 169.5 & 38.13 & 0.9610 & 33.78 & 0.9193 & 32.25 & 0.9005 & 32.43 & 0.9302 & - & - \\
        SwinIR-light \cite{SwinIR} & 910 & 244.2 & 38.14 & 0.9611 & 33.86 & 0.9206 & 32.31 & 0.9012 & 32.76 & 0.9340 & 39.12 & 0.9783 \\
        ELAN \cite{ELAN} & 621 & 203.1G & 38.17 & 0.9611 & 33.94 & 0.9207 & 32.30 & 0.9012 & 32.76 & 0.9340 & 39.11 & 0.9782\\
        SRFormer-light \cite{SRFormer} & 853 & 236.3 & 38.23 & 0.9613 & 33.94 & 0.9209 & 32.36 & 0.9019 & 32.91 & 0.9353 & 39.28 & 0.9785\\
        MaIR-tiny\cite{MaIR} & 878 & 174.1 & 38.18 & 0.9610 & 33.89 & 0.9209 & 32.31 & 0.9013 & 32.89 & 0.9346 & 39.22 & 0.9778\\
        MambaIRv2-light \cite{MambaIRv2} & 774 & 286.3 & \underline{38.26} & \underline{0.9615} & \underline{34.09} & \textbf{0.9221} & \underline{32.36} & \underline{0.9019} & \textbf{33.26} & \textbf{0.9378} & \underline{39.35} & \underline{0.9785}\\
        \textbf{FAHA-SR (Ours)} & 578 & 175.2 & \textbf{38.29} & \textbf{0.9616} & \textbf{34.11} & \underline{0.9220} & \textbf{32.37} & \textbf{0.9021} & \underline{33.13} & \underline{0.9369} & \textbf{39.45} & \textbf{0.9785} \\
        \hline
        \multicolumn{13}{c}{\textbf{3$\times$}} \\
        \hline
        CARN \cite{CARN} & 1,592 & 118.8 & 34.29 & 0.9255 & 30.29 & 0.8407 & 29.06 & 0.8034 & 28.06 & 0.8493 & 33.50 & 0.9440 \\
        IMDN \cite{IMDN} & 703 & 71.5 & 34.36 & 0.9270 & 30.32 & 0.8417 & 29.09 & 0.8046 & 28.17 & 0.8519 & 33.61 & 0.9445 \\
        LAPAR-A \cite{LAPAR-A} & 544 & 144.0 & 34.36 & 0.9267 & 30.34 & 0.8421 & 29.11 & 0.8054 & 28.15 & 0.8523 & 33.51 & 0.9441 \\
        LatticeNet\cite{LatticeNet} & 765 & 76.3 & 34.53 & 0.9281 & 30.39 & 0.8424 & 29.15 & 0.8059 & 28.33 & 0.8538 & - & -\\
        SwinIR-light\cite{SwinIR} & 918 & 111.2 & 34.62 & 0.9289 & 30.54 & 0.8463 & 29.20 & 0.8082 & 28.66 & 0.8624 & 33.98 & 0.9478\\
        ELAN \cite{ELAN} & 629 & 90.1 & 34.61 & 0.9288 & 30.55 & 0.8463 & 29.21 & 0.8081 & 28.69 & 0.8624 & 34.00 & 0.9478\\
        SRFormer-light\cite{SRFormer} & 861 & 105.4 & 34.67 & 0.9296 & 30.57 & 0.8469 & 29.26 & 0.8099 & 28.81 & 0.8655 & 34.19 & 0.9489\\
        MaIR-tiny \cite{MaIR} & 886 & 93.0 & 34.68 & 0.9292 & 30.54 & 0.8461 & 29.25 & 0.8088 & 28.83 & 0.8651 & 34.21 & 0.9484\\
        MambaIRv2-light \cite{MambaIRv2} & 781 & 126.7 & \underline{34.71} & \underline{0.9298} & \underline{30.68} & \underline{0.8483} & \underline{29.26} & \underline{0.8098} & \underline{29.01} & \underline{0.8689} & \underline{34.41} & \underline{0.9497} \\
        \textbf{FAHA-SR (Ours)} & 585 & 79.0 & \textbf{34.76} & \textbf{0.9303} & \textbf{30.69} & \textbf{0.8485} & \textbf{29.31} & \textbf{0.8109} & \textbf{29.06} & \textbf{0.8691} & \textbf{34.53} & \textbf{0.9503} \\
        \hline
        \multicolumn{13}{c}{\textbf{4$\times$}} \\
        \hline
        CARN \cite{CARN} & 1,592 & 90.9 & 32.13 & 0.8937 & 28.60 & 0.7806 & 27.58 & 0.7349 & 26.07 & 0.7837 & 30.47 & 0.9084\\
        IMDN \cite{IMDN} & 715 & 40.9 & 32.21 & 0.8948 & 28.58 & 0.7811 & 27.56 & 0.7353 & 26.04 & 0.7838 & 30.45 & 0.9075 \\
        LAPAR-A \cite{LAPAR-A} & 659 & 94.0 & 32.15 & 0.8944 & 28.61 & 0.7818 & 27.61 & 0.7366 & 26.14 & 0.7871 & 30.42 & 0.9074 \\
        LatticeNet\cite{LatticeNet} & 777 & 43.6 & 32.30 & 0.8962 & 28.68 & 0.7830 & 27.62 & 0.7367 & 26.25 & 0.7873 & - & -\\
        SwinIR-light \cite{SwinIR} & 930 & 63.6 & 32.44 & 0.8976 & 28.77 & 0.7858 & 27.69 & 0.7406 & 26.47 & 0.7980 & 30.92 & 0.9151\\
        ELAN \cite{ELAN} & 640 & 54.1 & 32.43 & 0.8975 & 28.78 & 0.7858 & 27.69 & 0.7406 & 26.54 & 0.7982 & 30.92 & 0.9150\\
        SRFormer-light \cite{SRFormer} & 873 & 62.8 & 32.51 & 0.8988 & 28.82 & 0.7872 & 27.73 & 0.7422 & 26.67 & 0.8032 & 31.17 & 0.9165\\
        MaIR-tiny\cite{MaIR} & 897 & 53.1 & 32.48 & 0.8985 & 28.81 & 0.7864 & 27.71 & 0.7414 & 26.60 & 0.8013 & 31.13 & 0.9161 \\
        MambaIRv2-light \cite{MambaIRv2} & 790 & 75.6 & \underline{32.51} & \underline{0.8992} & \underline{28.84} & \underline{0.7878} & \underline{27.75} & \underline{0.7426} & \underline{26.82} & \textbf{0.8079} & \underline{31.24} & \underline{0.9182}\\
        \textbf{FAHA-SR (Ours)} & 594 & 47.9 & \textbf{32.64} & \textbf{0.9003} & \textbf{28.90} & \textbf{0.7881} & \textbf{27.78} & \textbf{0.7434} & \textbf{26.84} & \underline{0.8066} & \textbf{31.36} & \textbf{0.9186} \\
        \bottomrule
    \end{tabular}
    \caption{Quantitative results of lightweight SR. Params and MACs are reported in K and G. \textbf{Bold} and \underline{underlined} denote the best and second-best results. FAHA-SR gains 0.01~dB, 0.06~dB, and 0.07~dB PSNR over MambaIRv2-light for $2\times$, $3\times$, and $4\times$ SR.}
    \label{tab:lightweight_SR}
\end{table*}

\subsection{Ablation Study}
\textbf{Ablation Study on Hybrid Attention: }As shown in Tab.~\ref{tab:lightweight_SR}, SwinIR-light \cite{SwinIR}, consisting solely of STBs, achieves inferior performance than FAHA-SR despite having 36.29\% more parameters. To validate the effectiveness of hybrid attention, we further compare FAHA-SR with FALA-SR, where hybrid attention blocks are replaced by LABs. As reported in Tab.~\ref{tab:ablation on HA}, FAHA-SR consistently outperforms FALA-SR on Set14 \cite{Set14} and Urban100 \cite{Urban100}, achieving an average PSNR gain of 0.325~dB with 22K fewer parameters. The result demonstrate that combining STB and LAB can effectively balance local and global feature modeling.
\begin{table}[t]
    \centering
    \setlength{\tabcolsep}{2pt}
    \begin{tabular}{cccccc}
        \toprule
        \multirow{2}{*}{\textbf{Method}} & \multirow{2}{*}{\textbf{Params}} & \multicolumn{2}{c}{\textbf{Set14}} & \multicolumn{2}{c}{\textbf{Urban100}}\\
         & & PSNR$\uparrow$ & SSIM$\uparrow$ & PSNR$\uparrow$ & SSIM$\uparrow$\\
        \midrule
        FALA-SR & 600K & 33.84 & 0.9199 & 32.75 & 0.9337 \\
        \textbf{FAHA-SR} & \textbf{578k} & \textbf{34.11} & \textbf{0.9220} & \textbf{33.13} & \textbf{0.9369}  \\
        \bottomrule
    \end{tabular}
    \caption{Ablation on hybrid attention. \textbf{FALA-SR} indicates Frequency-Aware Linear Attention variant of FAHA-SR.}
    \label{tab:ablation on HA}
\end{table}

\begin{figure}[t]
    \centering
    \includegraphics[width=\linewidth]{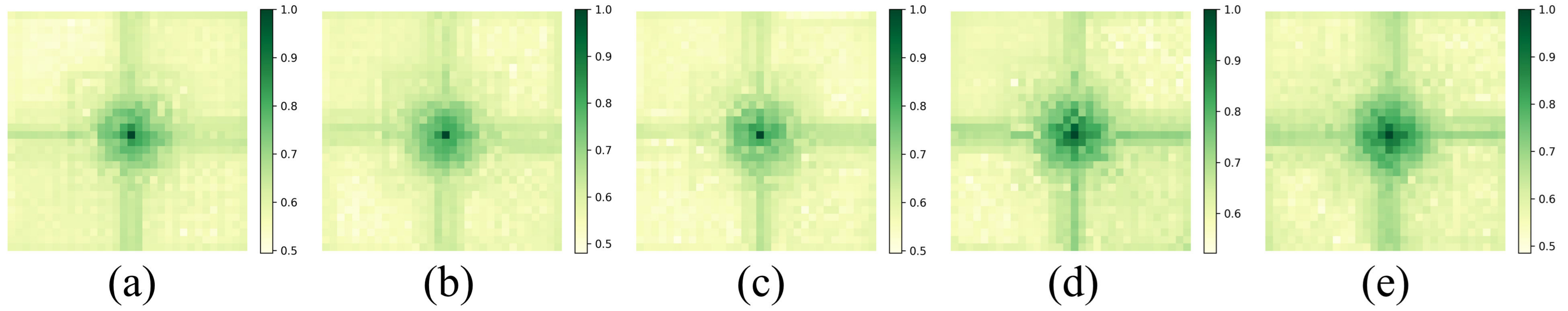}
    \caption{ERF visualization for different variants of LAB. (a-e) correspond to the five FAHA-SR variants (a-e) in Tab.~\ref{tab:ablation in LAB}.}
    \label{fig:erf}
\end{figure}

\textbf{Ablation Study on LAB Components: }To evaluate the contribution of individual components in LAB, we conduct ablation studies by progressively introducing the gating module, FAO-Shift (FAO), $\mathcal{L}_{swt}$, and CA-BiWKV (CA) under the $2\times$ super-resolution setting. Results on Set14 \cite{Set14} and Urban100 \cite{Urban100} are summarized in Tab.~\ref{tab:ablation in LAB}. For fair comparison, OmniShift \cite{RestoreRWKV} and BiWKV \cite{VisionRWKV} are adopted before introducing FAO-Shift and CA-BiWKV. Configuration (e), integrating all proposed components, achieves the best performance with an average PSNR of 33.62~dB. Although $\mathcal{L}_{swt}$ slightly decreases PSNR on Set14, it improves Urban100 by 0.13~dB, demonstrating its effectiveness in recovering high-frequency details. Furthermore, ERF visualizations in Fig.~\ref{fig:erf} show that incorporating FAO-Shift, $\mathcal{L}_{swt}$, and CA-BiWKV progressively enlarges the receptive field and strengthens horizontal/vertical responses, indicating enhanced frequency-aware spatial perception.
\begin{table*}[t]
    \centering
    \setlength{\tabcolsep}{3pt}
    \begin{tabular}{@{}lccccccccccccc@{}}
        \toprule
        & & & & \multicolumn{2}{c}{\textbf{Set5}} & \multicolumn{2}{c}{\textbf{Set14}} & \multicolumn{2}{c}{\textbf{B100}} & \multicolumn{2}{c}{\textbf{Urban100}} & \multicolumn{2}{c}{\textbf{Manga109}} \\
        \multirow{-2}{*}{\textbf{Method}} & \multirow{-2}{*}{\textbf{Scale}} & \multirow{-2}{*}{\textbf{Params}} & \multirow{-2}{*}{\textbf{Macs}} & PSNR$\uparrow$ & SSIM$\uparrow$ & PSNR$\uparrow$ & SSIM$\uparrow$ & PSNR$\uparrow$ & SSIM$\uparrow$ & PSNR$\uparrow$ & SSIM$\uparrow$ & PSNR$\uparrow$ & SSIM$\uparrow$ \\
        \midrule
        FAHA-SR & 2$\times$ & 578K & 175.2G & 38.29 & 0.9616 & 34.11 & 0.9220 & 32.37 & 0.9021 & 33.13 & 0.9369 & 39.45 & 0.9785 \\
        \textbf{FAHA-1M} & 2$\times$ & 1352K & 398.4G & \textbf{38.36} & \textbf{0.9618} & \textbf{34.12} & \textbf{0.9223} & \textbf{32.43} & \textbf{0.9027} & \textbf{33.37} & \textbf{0.9387} & \textbf{39.62} & \textbf{0.9781} \\
        \midrule
        FAHA-SR & 3$\times$ & 585K & 79.0G & 34.76 & 0.9303 & 30.69 & 0.8485 & 29.31 & 0.8109 & 29.06 & 0.8691 & 34.53 & 0.9503 \\
        \textbf{FAHA-1M} & 3$\times$ & 1536K & 197.8G & \textbf{34.87} & \textbf{0.9310} & \textbf{30.75} & \textbf{0.8492} & \textbf{29.34} & \textbf{0.8112} & \textbf{29.21} & \textbf{0.8719} & \textbf{34.74} & \textbf{0.9513} \\
        \midrule
        FAHA-SR & 4$\times$ & 594K & 47.9G & 32.64 & 0.9003 & 28.90 & 0.7881 & 27.78 & 0.7434 & 26.84 & 0.8066 & 31.36 & 0.9186 \\
        \textbf{FAHA-1M} & 4$\times$ & 1499K & 144.0G & \textbf{32.67} & \textbf{0.9007} & \textbf{28.97} & \textbf{0.7894} & \textbf{27.79} & \textbf{0.7436} & \textbf{26.88} & \textbf{0.8089} & \textbf{31.53} & \textbf{0.9199} \\
        \bottomrule
    \end{tabular}
    \caption{Evaluation of scaling behavior of FAHA-SR with increased model capacity over 1M parameters (FAHA-1M).}
    \label{tab:SR 1M}
\end{table*}
\begin{table}[t]
    \centering
    \setlength{\tabcolsep}{3pt}
    \begin{tabular}{cccccccc}
        \toprule
         & \textbf{Gating} & \textbf{FAO} & \textbf{$\mathcal{L}_{swt}$} & \textbf{CA} & \textbf{Set14} & \textbf{Urban100} & \textbf{Avg.} \\
         \midrule
         (a) & \ding{56} & \ding{56} & \ding{56} & \ding{56} & 33.94 & 32.99 & 33.47 \\
         (b) & \ding{52} & \ding{56} & \ding{56} & \ding{56} & 33.98 & 33.01 & 33.50 \\
         (c) & \ding{52} & \ding{52} & \ding{56} & \ding{56} & 34.07 & 33.06 & 33.57 \\
         (d) & \ding{52} & \ding{52} & \ding{52} & \ding{56} & 34.02 & \textbf{33.19} & 33.61 \\
         (e) & \ding{52} & \ding{52} & \ding{52} & \ding{52} & \textbf{34.11} & 33.13 & \textbf{33.62} \\
         \bottomrule
    \end{tabular}
    \caption{Ablation on the effectiveness of components in LAB.}
    \label{tab:ablation in LAB}
\end{table}

\textbf{Effect of Model Size: }To investigate the scalability of FAHA-SR, we construct a larger variant with over 1M parameters (denoted as FAHA-1M) by increasing the number of FAHA blocks. As reported in Tab.~\ref{tab:SR 1M}, FAHA-1M consistently outperforms FAHA-SR across all scaling factors, achieving average PSNR gains of 0.11~dB, 0.11~dB, and 0.06~dB for $2\times$, $3\times$, and $4\times$ super-resolution, respectively. On Manga109 \cite{Manga109}, FAHA-1M further improves PSNR by 0.17~dB, 0.21~dB, and 0.17~dB under the three scaling settings. These results demonstrate that FAHA-SR can effectively leverage increased model capacity for further performance improvement, validating its scalability.

\section{Conclusion}
In this paper, we propose FAHA-SR, a frequency-aware hybrid attention framework for efficient image super-resolution. By integrating window-based self-attention and linear attention, FAHA-SR achieves a favorable balance between reconstruction quality and model complexity. To enhance high-frequency detail recovery and spatial feature modeling, we introduce frequency-aware spatial mixing, frequency-aware channel mixing, and a gating mechanism into the linear attention block. Extensive experiments demonstrate that FAHA-SR achieves competitive reconstruction performance with substantially reduced parameters and computational cost.


\bibliography{aaai2027}


\end{document}